\documentclass[letterpaper]{article} 
\usepackage{aaai2027}  
\usepackage[hyphens]{url}  
\usepackage{graphicx} 
\usepackage{natbib}  
\usepackage{caption} 
\usepackage{algorithm}
\usepackage{algorithmic}
\usepackage{textcomp}
\usepackage{amsmath}
\usepackage{amssymb}
\usepackage{multirow}
\usepackage{makecell}
\usepackage{colortbl}
\usepackage{pifont}
\usepackage{xspace}
\newcommand{\eg}{\textit{e.g.}}
\newcommand{\ie}{\textit{i.e.}}

\usepackage{newfloat}
\usepackage{listings}
\DeclareCaptionStyle{ruled}{labelfont=normalfont,labelsep=colon,strut=off} 
\floatstyle{ruled}
\newfloat{listing}{tb}{lst}{}
\floatname{listing}{Listing}

\usepackage{booktabs}

\title{\textit{Minding in 360$^\circ$}: Perceiving and Predicting Beyond \\ the 2D Plane for Omni-Scene Understanding}
\author{
    Yuan Liu,
    Xuecai Hu$^{\dagger}$,
    Yong Wang$^{\ddagger}$,
    Shibei Meng,
    Zengbin Wang,
    Weijia Li,
    Xiangxiang Chu
}
\affiliations{
    \textsuperscript{\rm 1}Association for the Advancement of Artificial Intelligence\\

    1101 Pennsylvania Ave, NW Suite 300\\
    Washington, DC 20004 USA\\
    proceedings-questions@aaai.org
}

\title{\textit{Minding in 360$^\circ$}: Perceiving and Predicting Beyond \\ the 2D Plane for Omni-Scene Understanding}
\author {
    Yuan Liu\textsuperscript{\rm 1,\rm 2}$^{*}$,
    Xuecai Hu\textsuperscript{\rm 2}$^{\dagger}$,
    Yong Wang\textsuperscript{\rm 2}$^{\ddagger}$,
    Shibei Meng\textsuperscript{\rm 3},
    Zengbin Wang\textsuperscript{\rm 2},
    \\
    Weijia Li\textsuperscript{\rm 1},
    Xiangxiang Chu\textsuperscript{\rm 2}$^{\ddagger}$
}
\affiliations {
    \textsuperscript{\rm 1}Shenzhen International Graduate School, Tsinghua University\\
    \textsuperscript{\rm 2}AMAP, Alibaba Group\\
    \textsuperscript{\rm 3}The Chinese University of Hong Kong\\

}

\begin{document}

\makeatletter
\let\savedtitle\@title
\makeatother
\maketitle
\begingroup
\renewcommand{\thefootnote}{\fnsymbol{footnote}}
\footnotetext[1]{Work done during an internship at AMAP, Alibaba Group.}
\footnotetext[2]{Project lead.\hspace{0.5em}$^\ddagger$Corresponding authors.}
\endgroup
\makeatletter
\def\maketitlesupplementary{%
   \clearpage
   \twocolumn[%
    \centering
    \vskip 0.2in
    {\LARGE\bf \savedtitle \par}
    \vskip 0.1in
    {\Large Supplementary Material \par}
    \vskip 0.25in
   ]%
}
\makeatother%

\begin{abstract}
In contrast to 2D perspective images with a narrow field-of-view (FOV), omnidirectional scenes (omni-scenes) encompass a continuous 360$^\circ$ scope, yielding broader spatial coverage and richer contextual semantics.
While Multimodal Large Language Models (MLLMs) have significantly advanced general vision-language tasks, they still face two primary challenges in comprehending panoramic environments under Equirectangular Projection (ERP).
(1) \textbf{Vulnerability to spatial distortion in ERP panoramas.}
The geometric distortion and uneven spatial sampling of panoramas make it difficult for MLLMs with 2D perspective pre-training to model panoramic 3D spatial representations.
(2) \textbf{Susceptibility to massive context-irrelevant elements.}
The continuous 360$^\circ$ FOV of omni-scenes inherently encompasses extensive contextual information, making it more challenging for MLLMs to focus on target regions.
To address the aforementioned limitations, we propose the \textit{Minding360$^\circ$} framework, integrating panoramic 3D spatial modeling with target-oriented latent prediction.
First, to overcome the spatial distortions in panoramas, we design a dual-encoder architecture comprising a 3D and a 2D encoder to jointly model panoramic spatial and semantic representations.
Second, to mitigate the distraction of context-irrelevant elements, we introduce a dual-stream latent predictive paradigm, leveraging spatial and semantic latent tokens to guide the model to focus on the target.
Furthermore, to facilitate this predictive paradigm, we design a target-driven data construction strategy to extract target features, supervising the latent representations.
Experiments show that our approach achieves state-of-the-art performance across multiple benchmarks.
Notably, on PanoSpace-Bench, \textit{Minding360$^\circ$} yields a gain of 10.1 points over the baseline in average score.
\end{abstract}


\section{Introduction}
Distinct from 2D perspective images characterized by a narrow field-of-view (FOV), omnidirectional scenes (omni-scenes) feature a complete 360$^\circ$ FOV, providing broader spatial coverage and richer contextual information~\cite{lin2025one}.
With the development of virtual reality (VR)~\cite{lin2025hqgs}, autonomous driving~\cite{qi2019amodal,yuan2026autodriver}, and embodied robotics~\cite{wan2025rapid}, the comprehension of 3D spatial and semantic properties in such immersive environments has drawn increasing attention within the research community.
Despite their broad applicability, these panoramic representations introduce intrinsic challenges, such as geometric distortion, uneven spatial sampling, and boundary continuity, arising from the Equirectangular Projection (ERP)~\cite{ai2025survey}.

\begin{figure}[tp]
    \centering
    \includegraphics[width=\linewidth]{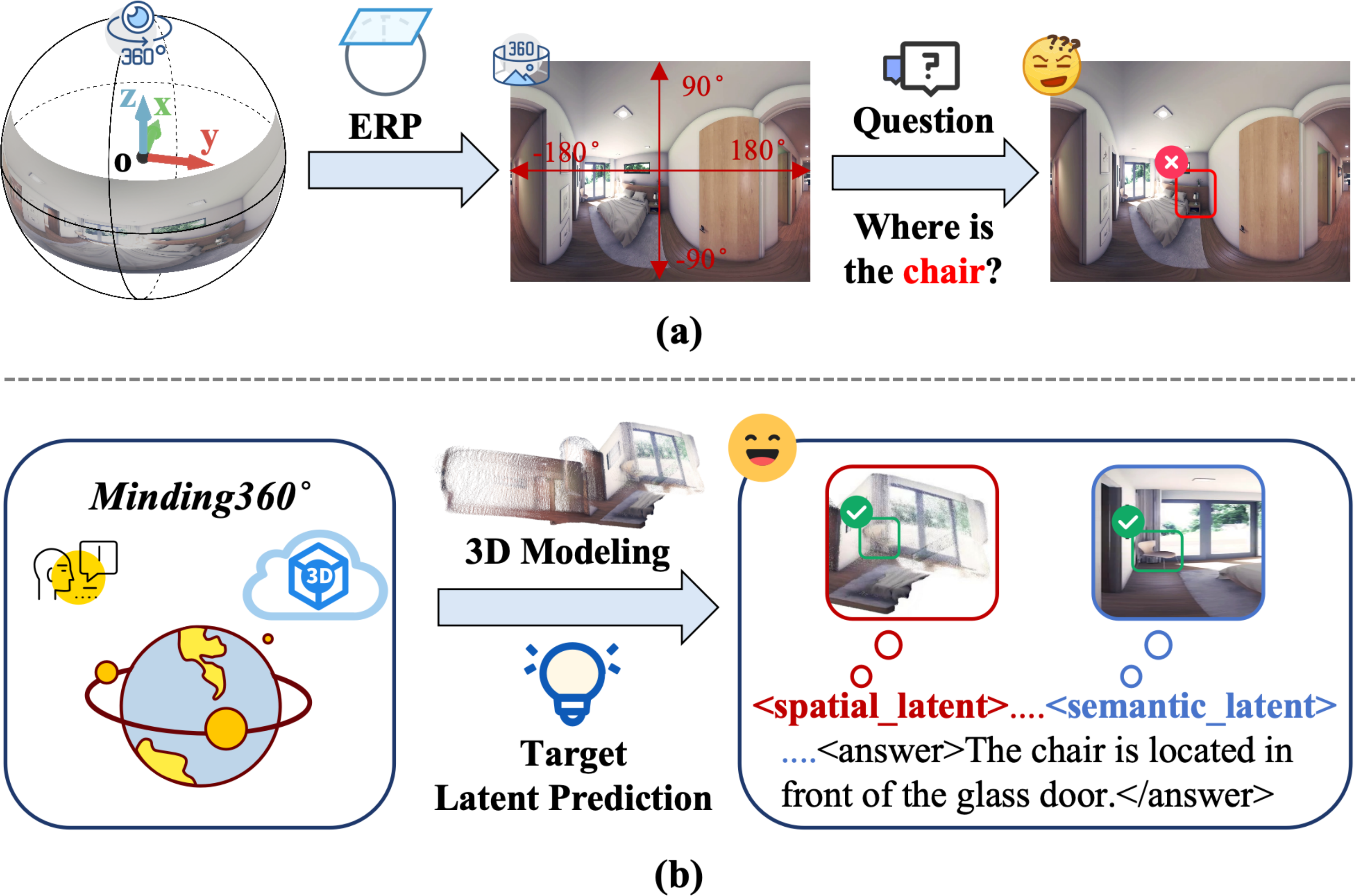}
    \captionof{figure}{(a) illustrates that MLLMs struggle with spatial distortion and distraction from context-irrelevant elements in omni-scenes. (b) presents the \textit{Minding360$^\circ$} framework integrating panoramic 3D modeling with target-oriented latent prediction to enhance panoramic spatial understanding.}
\label{fig:Introduction}
\vspace{-0.3cm}
\end{figure}

While Multimodal Large Language Models (MLLMs) have demonstrated remarkable capabilities in achieving alignment between visual perception and natural language comprehension~\cite{qwen3.7, singh2025openai, google_gemini_3}, their holistic spatial understanding of omni-scenes remains limited~\cite{dongfang2026multimodal}.
As shown in Figure~\ref{fig:Introduction} (a), existing MLLMs face two primary challenges:
(1) \textbf{Vulnerability to spatial distortion in ERP panoramas.}
Due to the geometric distortion and uneven spatial sampling of panoramas, MLLMs pre-trained on 2D perspective images struggle to model panoramic 3D spatial representations.
(2) \textbf{Susceptibility to massive context-irrelevant elements.}
Given the continuous 360° FOV, omni-scenes encompass richer contextual information, making it more challenging for MLLMs to focus on target regions.
To address the aforementioned limitations, we propose the \textit{Minding360$^\circ$} framework, as demonstrated in Figure~\ref{fig:Introduction} (b).
This framework integrates panoramic 3D spatial modeling with target-oriented latent prediction to facilitate the holistic spatial understanding of omni-scenes.
Specifically, to overcome the spatial distortions inherent in ERP panoramas, we incorporate 3D priors provided by the panoramic geometry foundation model PanoVGGT~\cite{guo2026panovggt}.
Building upon this, we design a \textit{dual-encoder architecture} consisting of a 2D encoder initialized from an MLLM to encode semantic representations, and a pre-trained 3D encoder (\ie, PanoVGGT) to model panoramic spatial representations.
Subsequently, by adaptively fusing 2D semantic and 3D spatial features, this architecture effectively facilitates the spatial perception of omni-scenes for MLLMs.
Furthermore, aiming to mitigate the distraction of massive context-irrelevant elements, we propose a \textit{dual-stream latent predictive paradigm}, guiding the model to precisely focus on the target within the latent space.
Concretely, the MLLM initially utilizes spatial and semantic latent tokens to implicitly predict task-relevant representations, consequently yielding more accurate answers.
To facilitate this predictive paradigm, we further develop a target-driven data construction strategy to identify task-relevant regions in the panorama, subsequently extracting spatial features via the 3D foundation model and semantic features via the MLLM's visual encoder.
Building upon this, we supervise the spatial and semantic latent tokens with the corresponding extracted features, internalizing the 3D and 2D latent representations of the target.
Our main contributions are summarized as follows:
\textbf{1)} In this work, we introduce the \textit{Minding360$^\circ$} framework to facilitate holistic spatial understanding of omni-scenes. Specifically, to overcome the spatial distortions in panoramas, we design a dual-encoder architecture to jointly model panoramic 3D spatial and 2D semantic representations.
\textbf{2)} Furthermore, to mitigate the distraction of context-irrelevant elements, we propose a dual-stream latent predictive paradigm, utilizing spatial and semantic latent tokens to guide the model toward the target. To facilitate this paradigm, we design a target-driven data construction strategy to extract target features, thereby supervising the latent representations.
\textbf{3)} Experiments show that \textit{Minding360$^\circ$} achieves state-of-the-art performance across multiple benchmarks.
Notably, on PanoSpace-Bench~\cite{wang2026panoworld}, our method outperforms the baseline by 10.1 points in overall score.

\section{Related Work}

\subsection{Omnidirectional Scene Understanding}
In contrast to conventional perspective scenes with a narrow FOV, omni-scene understanding presents unique spatial distortion challenges~\cite{ai2025survey}.
To address this challenge, previous studies are primarily categorized into two paradigms~\cite{lin2025one}: distortion-aware and projection-driven methods.
Distortion-aware approaches leverage spatially adaptive designs~\cite{yu2023osrt, zhao2023stripe, tian2022viewport} (\eg, attention windows) or utilize distortion maps~\cite{sun2023opdn, liu2025distortion, nishiyama2021360} to capture holistic spatial information.
Additionally, projection-driven methods~\cite{lee2025ulayout, deng2025omnistereo, zhang2025sgformer, li2022deep} employ various other projection formats, such as Cubemap Projection~\cite{bai2024glpanodepth} and Spherical Projection~\cite{da20223d}, to acquire multiple perspective views with minimal distortion, complementing the ERP representation.
Currently, MLLM-based approaches significantly advance the progress of omni-scene understanding~\cite{he2026omnicot, dongfang2026multimodal, yang2025odi, zhang2025towards}.
Specifically, \textit{Thinking in 360$^\circ$}~\cite{yu2026thinking} formulates the panoramic search task as sequential perspective exploration, decomposing a complete panorama into multiple local perspective views.
In contrast to the search strategy based on random FOV initialization~\cite{yu2026thinking}, EAGLE-360~\cite{xu2026eagle} initially utilizes panoramic priors to establish preliminary orientation, subsequently conducting local fine-grained exploration across perspective images, while HEE~\cite{ma2026towards} explores query-relevant entities in high-resolution images. Related task-oriented perception methods include reasoning-based
detection in Lenna~\cite{wei2025lenna}, socio-semantic segmentation
in SocioReasoner~\cite{wang2026urban}, and active 3D grounding
in Urbex~\cite{wang2026urbex}.
Additionally, several studies directly employ full panoramic images as input to facilitate more efficient 360$^\circ$ spatial understanding.
In particular, PanoLM~\cite{fan2026more} proposes a panoramic sparse attention to capture both local patterns and long-range spatial dependencies, while PanoWorld~\cite{wang2026panoworld} designs a spherical spatial cross-attention to extract spherical geometry information.
However, existing panoramic approaches struggle to focus on targets in complex contexts.
\subsection{Latent Predictive Modeling}
Motivated by JEPA~\cite{assran2023self, assran2025v}, several approaches~\cite{yao2025navmorph, liu2026navforesee} guide the model toward precise decision-making by implicitly predicting task-relevant representations within the latent space.
In particular, to enhance the mathematical and logical reasoning of Large Language Models (LLMs), \textsc{Coconut}~\cite{hao2024training} replaces Chain-of-Thought (CoT) tokens with continuous hidden states to encode multiple alternative reasoning paths simultaneously, facilitating unconstrained reasoning within the latent space.
Distinct from merely utilizing latent representations as decoding signals~\cite{hao2024training}, CCoT~\cite{cheng2024compressed} generates continuous contemplation tokens grounded in text, thereby enabling the decoding of reasoning chains from compressed representations.
Moreover, visual latent modeling~\cite{chu2025usp} and multimodal latent reasoning~\cite{li2025latent, wang2026monet, yang2026machine, han2026visual} have been explored to enhance visual understanding.
Cambrian-\textit{S}~\cite{yang2025cambrian} adopts next-frame latent prediction to actively infer future semantic dynamics.
Alternatively, \textit{3DThinker}~\cite{chen2026think} introduces latent tokens to predict 3D geometric structures, thereby enhancing spatial understanding. 
Unlike the aforementioned methods, \textit{Minding360$^\circ$} incorporates a dual-stream latent predictive paradigm, internalizing both the 2D semantics and 3D spatial representations of target regions within the MLLM.

\begin{figure*}[tp]
\centering
\includegraphics[width=0.9\linewidth]{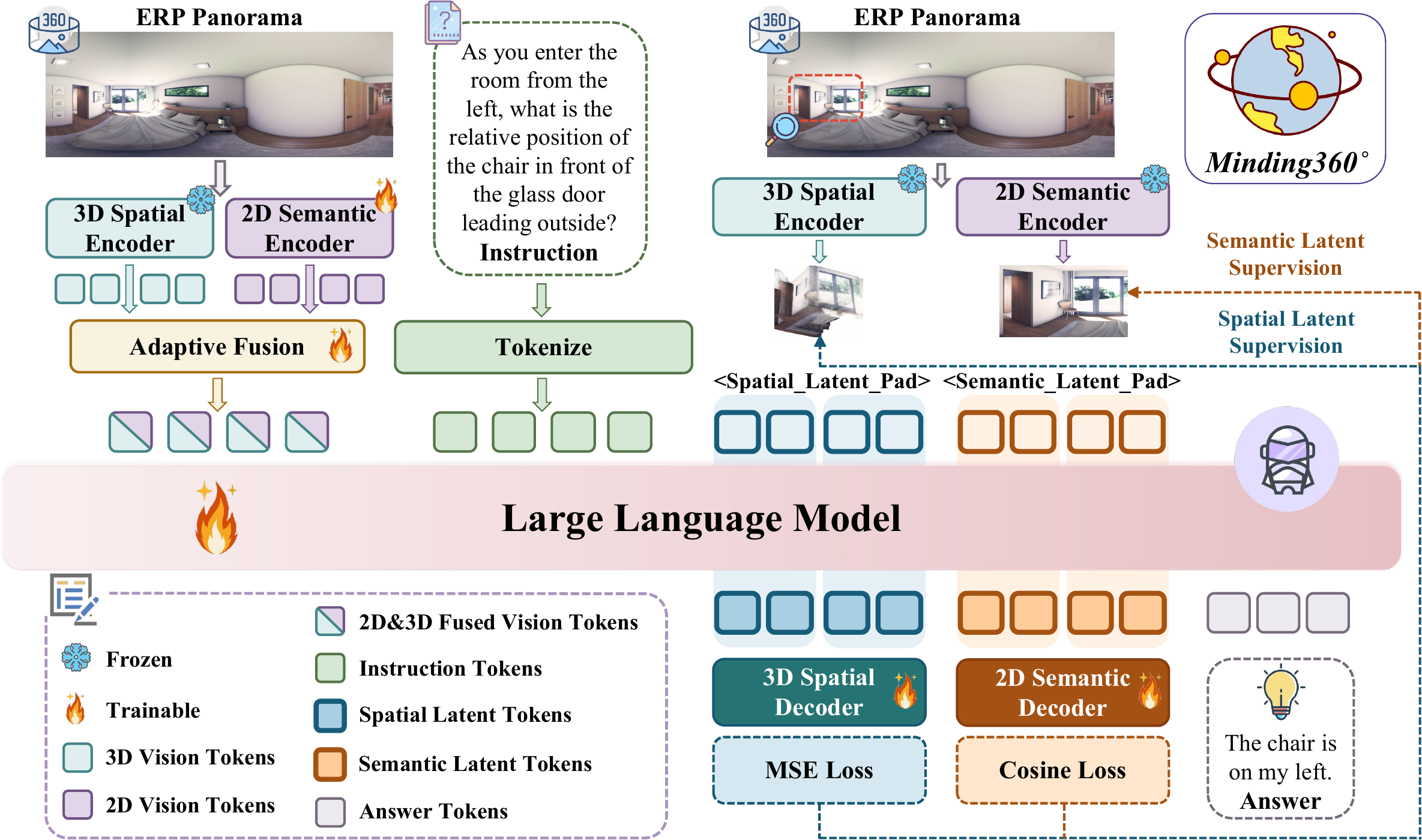}
    \captionof{figure}{\textbf{Overview of the \textit{Minding360$^\circ$} framework.} This framework integrates a 3D spatial encoder with a 2D semantic encoder to model panoramic spatial and semantic representations. Subsequently, spatial and semantic latent tokens of the target region are supervised by MSE and Cosine losses to predict its 3D and 2D representations, respectively, thereby guiding the model to generate more accurate responses.}
\label{fig:method}
\vspace{-0.3cm}
\end{figure*}

\section{Method}

\subsection{Overview}
To facilitate a holistic spatial understanding of omni-scenes, we propose the \textit{Minding360$^\circ$} framework as illustrated in Figure~\ref{fig:method}.
In particular, to overcome the spatial distortions inherent in ERP panoramas, we design a dual-encoder architecture that integrates a 3D spatial encoder with a 2D semantic encoder to jointly model panoramic spatial and semantic representations.
Furthermore, aiming to mitigate the distraction of massive context-irrelevant elements, we introduce a dual-stream latent predictive paradigm, guiding the model to precisely predict the target's 3D and 2D representations.
\subsection{Dual-Encoder Architecture}
The geometric distortion and uneven spatial sampling of panoramas make it difficult for MLLMs with 2D perspective pre-training to model panoramic 3D spatial and 2D semantic representations.
Based on this, we utilize the panoramic geometry foundation model PanoVGGT~\cite{guo2026panovggt} to provide 3D spatial priors.
Specifically, given a panoramic image $I \in \mathbb{R}^{H \times W \times 3}$, we employ a dual-encoder architecture to jointly extract panoramic 2D semantic and 3D spatial features.
The 2D encoder $\mathcal{E}_{\text{2D}}$, initialized from the vision encoder of an MLLM, encodes semantic representations $\mathbf{F}_{\text{sem}}$:
\begin{equation}
    \mathbf{F}_{\text{sem}} = \mathcal{E}_{\text{2D}}(I) \in \mathbb{R}^{N \times D_s},
\end{equation}
where $N$ represents the number of semantic visual tokens and $D_s$ denotes the semantic feature dimension.
Meanwhile, the pre-trained 3D encoder $\mathcal{E}_{\text{3D}}$ explicitly models 3D spatial representations $\mathbf{F}_{\text{spa}}$ of the omni-scene:
\begin{equation}
    \mathbf{F}_{\text{spa}} = \mathcal{E}_{\text{3D}}(I) \in \mathbb{R}^{M \times D_g},
\end{equation}
where $M$ and $D_g$ refer to the number of spatial visual tokens and the spatial feature dimension, respectively.
Moreover, to integrate 2D semantic and 3D spatial features, we construct an adaptive fusion module.
First, both 2D and 3D features are normalized and projected into a shared attention space with dimension $D_a$:
\begin{equation}
\begin{aligned}
    \mathbf{Q} &= \text{LN}(\mathbf{F}_{\text{sem}}) \mathbf{W}_Q, \\
    \mathbf{K} &= \text{LN}(\mathbf{F}_{\text{spa}}) \mathbf{W}_K, \\
    \mathbf{V} &= \text{LN}(\mathbf{F}_{\text{spa}}) \mathbf{W}_V,
\end{aligned}
\end{equation}
where $\text{LN}(\cdot)$ denotes layer normalization.
$\mathbf{W}_Q \in \mathbb{R}^{D_s \times D_a}$ transforms the 2D semantic representations $\mathbf{F}_{\text{sem}}$ into the query subspace, while $\mathbf{W}_K, \mathbf{W}_V \in \mathbb{R}^{D_g \times D_a}$ project the 3D spatial representations $\mathbf{F}_{\text{spa}}$ into the key and value subspaces.
Second, we leverage cross-attention~\cite{vaswani2017attention} to aggregate spatial features under the guidance of semantic queries, yielding the composite representations $\mathbf{A} \in \mathbb{R}^{N \times D_a}$:
\begin{equation}
    \mathbf{A} = \text{LN}\left(\text{MHA}(\mathbf{Q}, \mathbf{K}, \mathbf{V})\right),
\end{equation}
where $\text{MHA}(\cdot)$ denotes multi-head cross-attention with 8 attention heads.
Subsequently, to achieve adaptive feature fusion, we modulate the composite representations $\mathbf{A}$ via a learnable gating filter, deriving the spatial enhancement features $\hat{\mathbf{F}} \in \mathbb{R}^{N \times D_s}$:
\begin{equation}
    \hat{\mathbf{F}} = \phi(\mathbf{A}) \odot \sigma(\psi(\mathbf{A})),
\end{equation}
where both $\phi(\cdot)$ and $\psi(\cdot)$ are two-layer MLPs mapping $\mathbf{A}$ into a feature space with dimension $D_s$.
Additionally, $\sigma(\cdot)$ denotes the sigmoid function, and $\odot$ represents element-wise multiplication.
This adaptive mechanism ensures the progressive integration of spatial features during training, effectively preserving the original knowledge of the MLLM. 
Building upon this, the final fused visual features $\mathbf{F}_{\text{fuse}} \in \mathbb{R}^{N \times D_s}$ are obtained through a residual connection:
\begin{equation}
    \mathbf{F}_{\text{fuse}} = \mathbf{F}_{\text{sem}} + \hat{\mathbf{F}}.
\end{equation}
Overall, our dual-encoder architecture effectively models panoramic 3D spatial and 2D semantic representations, facilitating a holistic spatial perception of omni-scenes. 

\subsection{Dual-Stream Latent Prediction}
Due to the continuous 360° FOV, omni-scenes contain extensive contextual information, making it challenging for MLLMs to precisely focus on target regions.
To address this challenge, we propose a dual-stream latent predictive paradigm, internalizing both spatial and semantic representations of the target within the latent space.

\begin{figure}[tp]
    \centering
    \includegraphics[width=\linewidth]{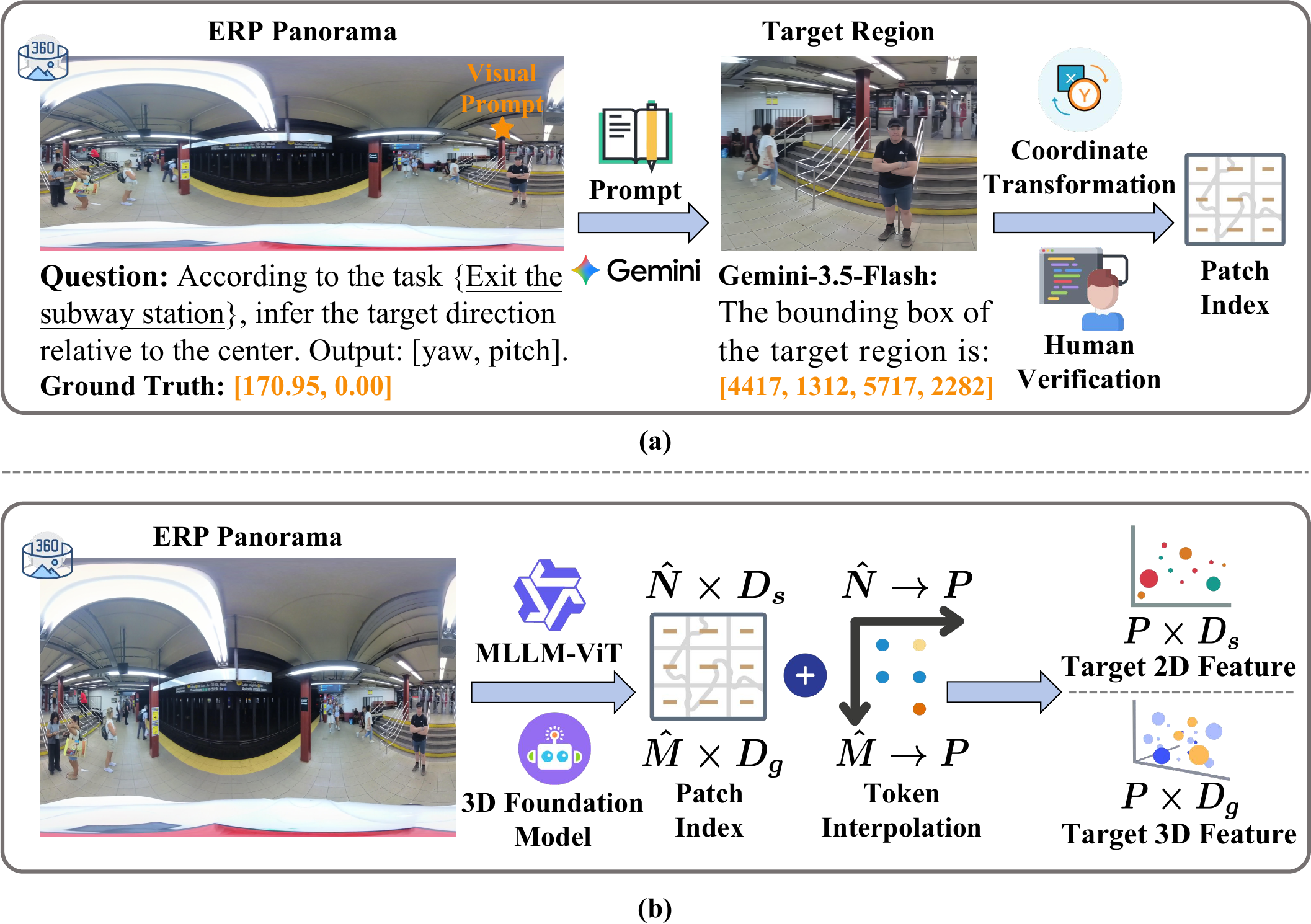}
    \captionof{figure}{(a) illustrates the construction of the target's patch indices within the panorama. (b) shows the extraction of the target's 2D semantic and 3D spatial features. The 2D and 3D features comprise $\hat{N}$ and $\hat{M}$ tokens, respectively, and are subsequently interpolated to a fixed sequence length of $P$.}
\label{fig:data_construction}
\end{figure}

\subsubsection{Target-Driven Data Construction}
Given that existing datasets~\cite{wang2026panoworld, yu2026thinking} lack fine-grained annotations for task-relevant regions in panoramas, we introduce a target-driven data construction strategy.
As demonstrated in Figure~\ref{fig:data_construction} (a), we first provide the panoramic images with question-answer pairs from public datasets to the advanced MLLM Gemini-3.5-Flash~\cite{google_gemini_3}, prompting it to output the bounding box coordinates of the target regions.
In particular, for a subset of the data, we utilize equirectangular projection (ERP) to transform the annotations of the target's rotation angles (\textit{i.e.}, yaw and pitch) relative to the scene center into coordinates representing its position.
These coordinates then serve as visual prompts to guide the reasoning process of Gemini-3.5-Flash, thereby more precisely predicting task-relevant regions.
To ensure data quality, we randomly sample a 10\% subset from each dataset for human verification and rectify inaccurate labels.
Building upon this, to preserve the position information of the target within the global context, we convert its bounding box coordinates into the corresponding patch indices to facilitate further feature construction.
As shown in Figure~\ref{fig:data_construction} (b), we initially extract the panoramic 2D semantic and 3D spatial features offline via the vision encoder of the MLLM and the 3D foundation model (\ie, PanoVGGT), respectively.
Furthermore, we leverage the patch indices to obtain the 2D and 3D target features, which consist of $\hat{N}$ and $\hat{M}$ tokens respectively, subsequently interpolating them to a fixed sequence length of $P$.
More details are provided in the appendix.
\begin{table*}[tp]
\centering
\renewcommand{\arraystretch}{0.8}
\resizebox{\textwidth}{!}{%
\scriptsize
\begin{tabular}{l|c|ccc|cccc|ccc|c}
\toprule
\multirow{2}{*}{\textbf{Method}} & \multirow{2}{*}{\makecell{\textbf{Overall}}} & \multicolumn{3}{c|}{\textbf{Localization}} & \multicolumn{4}{c|}{\textbf{Spherical Relation}} & \multicolumn{3}{c|}{\textbf{3D Spatial}} & \multicolumn{1}{c}{\textbf{ERP}} \\
\cmidrule(lr){3-5} \cmidrule(lr){6-9} \cmidrule(lr){10-12} \cmidrule(lr){13-13}
 & & Abs.\ Dir. & BFOV & Avg. & Rel.\ Dir. & Rot. & Reori. & Avg. & Dist. & Rel.\ 3D & Avg. & Seam \\
\midrule
\rowcolor{gray!15} \multicolumn{13}{c}{\textit{\textbf{Zero-Shot (Commercial Models)}}} \\
Gemini-3.5-Flash & 48.2 & 52.8 & 19.1 & 36.0 & 49.2 & 63.6 & 44.8 & 52.5 & 58.4 & 38.0 & 48.2 & 60.0 \\
Qwen3.7-Max & 60.1 & 89.6 & 14.8 & 52.2 & 56.4 & 88.4 & 72.4 & 72.4 & 53.2 & 30.0 & 41.6 & 75.6 \\
Gemini-3.1-Pro & 65.0 & 92.4 & 25.2 & 58.8 & 74.4 & 88.0 & 71.2 & 77.9 & 55.2 & 39.2 & 47.2 & 74.0 \\
GPT-5.5 & \underline{72.7} & \underline{95.2} & 65.7 & 80.5 & \underline{76.8} & \underline{92.0} & \underline{74.8} & \underline{81.2} & 52.8 & 38.4 & 45.6 & \underline{85.8} \\
\midrule
\rowcolor{gray!15} \multicolumn{13}{c}{\textit{\textbf{Zero-Shot (Open-Source Models)}}} \\
InternVL3.5-8B-Instruct & 26.6 & 24.8 & 2.9 & 13.9 & 28.8 & 26.4 & 25.2 & 26.8 & 52.4 & 26.8 & 39.6 & 25.6 \\
Qwen3-VL-8B-Instruct & 28.8 & 47.6 & 2.2 & 24.9 & 28.4 & 21.2 & 27.2 & 25.6 & 45.6 & 23.6 & 34.6 & 34.4 \\
Qwen3.5-9B & 27.8 & 25.2 & 1.4 & 13.3 & 32.2 & 22.6 & 26.3 & 27.0 & 48.6 & 24.5 & 36.6 & 41.2 \\
\midrule
\rowcolor{gray!15} \multicolumn{13}{c}{\textit{\textbf{Panoramic Fine-Tuned}}} \\
PanoWorld & 59.4 & 93.7 & \underline{73.3} & \underline{83.5} & 42.6 & 52.4 & 47.2 & 47.4 & \underline{59.6} & \underline{40.6} & \underline{50.1} & 65.5 \\
\textbf{\textit{Minding360$^\circ$} (Ours)} & \textbf{87.3} & \textbf{96.4} & \textbf{89.3} & \textbf{92.9} & \textbf{90.0} & \textbf{98.8} & \textbf{88.4} & \textbf{92.4} & \textbf{61.2} & \textbf{88.4} & \textbf{74.8} & \textbf{86.0} \\
\bottomrule
\end{tabular}
}
\caption{Quantitative results of commercial, open-source, and fine-tuned models on PanoSpace-Bench. This benchmark evaluates model performance across the four tasks: Panoramic Localization, Spherical Relational Reasoning, Omnidirectional 3D Spatial Reasoning, and ERP Representation Properties. The best results are highlighted in bold, while the second-best are underlined.}
\label{tab:performance_panospace_bench}
\end{table*}

\subsection{Supervision for Latent Prediction}
Aiming to guide the model in precisely attending to the target region within omni-scenes, we introduce spatial and semantic latent tokens to implicitly predict task-relevant representations.
To facilitate this paradigm, we supervise these latent representations with the extracted target features.
For each training example $(Q, I, R)$ consisting of a question $Q$, a panoramic image $I$, and a ground-truth response $R$, we introduce a sequence of $U$ spatial placeholder tokens $T_{\text{spa}} = \{t_{\text{spa}}^u\}_{u=1}^U$ and $V$ semantic placeholder tokens $T_{\text{sem}} = \{t_{\text{sem}}^v\}_{v=1}^V$ (\ie, \verb|<spatial_latent_pad>| \dots \verb|<semantic_latent_pad>| \dots) at the beginning of $R$.
Subsequently, the MLLM $f_{\theta}(\cdot)$ parameterized by $\theta$ encodes the context and generates the last-layer hidden states corresponding to $T_{\text{spa}}$ and $T_{\text{sem}}$:
\begin{equation}
    \mathbf{H} = f_{\theta}(Q, I, T_{\text{spa}}, T_{\text{sem}}) = \left[ \mathbf{H}_{Q}; \mathbf{H}_{I}; \mathbf{H}_{\text{spa}}; \mathbf{H}_{\text{sem}} \right],
\end{equation}
where $\mathbf{H}_{\text{spa}} \in \mathbb{R}^{U \times d} \text{ and } \mathbf{H}_{\text{sem}} \in \mathbb{R}^{V \times d}$ denote the predicted spatial and semantic latent representations of the target, respectively.
$\mathbf{H}_{Q}$ and $\mathbf{H}_{I}$ represent the hidden states of the question and image.
Based on this, we incorporate 3D spatial and 2D semantic latent reconstruction decoders (\ie, $\text{Decoder}_{\text{3D}}$ and $\text{Decoder}_{\text{2D}}$) to recover the extracted target features from the latent representations with dimension $D_h$:
\begin{equation}
    \tilde{\mathbf{F}}_{\text{spa}} = \text{Decoder}_{\text{3D}}(\mathbf{H}_{\text{spa}}), \ \tilde{\mathbf{F}}_{\text{sem}} = \text{Decoder}_{\text{2D}}(\mathbf{H}_{\text{sem}}),
\end{equation}
where $\tilde{\mathbf{F}}_{\text{spa}} \in \mathbb{R}^{P \times D_g}$ and $\tilde{\mathbf{F}}_{\text{sem}} \in \mathbb{R}^{P \times D_s}$ denote the reconstructed spatial and semantic target features, respectively.
$P$ stands for the sequence length of the target features.
Specifically, both $\text{Decoder}_{\text{3D}}$ and $\text{Decoder}_{\text{2D}}$ consist of a two-layer MLP and a two-layer token resampler to align with the dimension and sequence length of the target features, respectively.
To achieve the alignment between the latent representations and the extracted target features, we first supervise the reconstructed spatial features $\tilde{\mathbf{F}}_{\text{spa}}$ using the Mean Squared Error (MSE) as the spatial reconstruction loss $\mathcal{L}_{\text{spa}}$:
\begin{equation}
    \mathcal{L}_{\text{spa}} =
    \frac{
        \left\lVert
        \tilde{\mathbf{F}}_{\text{spa}} -
            \mathbf{F}_{\text{spa}}^{\text{tgt}}
        \right\rVert_2^2
    }{P D_g},
\end{equation}
where $\mathbf{F}_{\text{spa}}^\text{tgt}$ represents the extracted spatial features of the target.
By assessing the Euclidean distance between the reconstructed spatial features and the ground truth, the spatial reconstruction loss enables the MLLM to internalize 3D geometric structures, thereby achieving precise spatial awareness.
Moreover, to supervise the reconstructed semantic features $\tilde{\mathbf{F}}_{\text{sem}}$, we employ the cosine distance as the semantic reconstruction loss $\mathcal{L}_{\text{sem}}$:
\begin{equation}
    \mathcal{L}_{\text{sem}} = 1 - \frac{\tilde{\mathbf{F}}_{\text{sem}} \cdot \mathbf{F}_{\text{sem}}^\text{tgt}}{\|\tilde{\mathbf{F}}_{\text{sem}}\| \cdot \|\mathbf{F}_{\text{sem}}^\text{tgt}\|},
\end{equation}
where $\mathbf{F}_{\text{sem}}^\text{tgt}$ denotes the extracted semantic features of the target.
In contrast to the spatial reconstruction loss that optimizes geometric distances, the semantic reconstruction loss encourages conceptual consistency, facilitating a comprehensive understanding of the target~\cite{fan2026prospect}.
On the other hand, to ensure accurate answer generation conditioned on the latent representations, we employ cross-entropy as the text generation loss $\mathcal{L}_{\text{text}}$ to optimize the model's responses:
\begin{equation}
\mathcal{L}_{\text{text}} = - \sum_{i=1}^{\vert{}R\vert{}} \log P_{\theta}(r_i \mid Q, I, T_{\text{spa}}, T_{\text{sem}}, R_{<i}),
\end{equation}
where $r_i$ denotes the $i$-th token of the ground-truth response $R$, and $R_{<i}$ refers to preceding tokens.
$P_{\theta}(r_i \mid \cdot)$ represents the predicted probability for $r_i$ by the MLLM.
Building upon this, the overall supervised fine-tuning (SFT) objective is formulated as the sum of the spatial and semantic reconstruction losses, and the text generation loss: 
\begin{equation}
    \mathcal{L} = 
    \mathcal{L}_{\text{spa}} +
    \lambda_{\text{sem}} \mathcal{L}_{\text{sem}} + 
    \mathcal{L}_{\text{text}}.
\end{equation}
where the hyperparameter $\lambda_{\text{sem}}$ modulates the importance of the semantic reconstruction loss.
During the inference phase, the model initially utilizes spatial and semantic latent tokens to predict the 3D and 2D representations of the target, thereby generating more accurate answers. 
Specifically, the inference process eliminates the reliance on 3D and 2D latent reconstruction decoders.
\begin{table*}[tp]
\centering
\renewcommand{\arraystretch}{0.75}
\resizebox{\textwidth}{!}{%
\scriptsize
\begin{tabular}{l|c|cccc|ccc|ccccc}
\toprule
\multirow{2}{*}{\textbf{Method}} & \multirow{2}{*}{\textbf{Overall}} & \multicolumn{4}{c|}{\textbf{PanoVQA-N}} & \multicolumn{3}{c|}{\textbf{PanoVQA-O}} & \multicolumn{5}{c}{\textbf{PanoVQA-D}} \\
\cmidrule(lr){3-6} \cmidrule(lr){7-9} \cmidrule(lr){10-14}
 & & \textbf{N1} & \textbf{N2} & \textbf{N3} & \textbf{N4} & \textbf{O1} & \textbf{O2} & \textbf{O3} & \textbf{D1} & \textbf{D2} & \textbf{D3} & \textbf{D4} & \textbf{D5} \\
\midrule
\rowcolor{gray!15} \multicolumn{14}{c}{\textit{\textbf{Zero-Shot (Commercial Models)}}} \\
Gemini-3.1-Pro & 21.6 & 10.5 & 18.9 & 10.9 & 15.1 & 8.6 & 20.1 & 26.7 & 11.1 & 18.7 & 39.7 & 32.3 & 46.9 \\
Qwen3.7-Max & 31.8 & 18.8 & 33.2 & 20.1 & 23.1 & 11.8 & 38.3 & 44.7 & 16.9 & 24.5 & 54.1 & 53.7 & 42.8 \\
Gemini-3.5-Flash & 33.3 & 14.8 & 23.2 & 20.3 & 18.7 & 10.2 & 44.9 & 52.5 & 14.2 & 27.3 & 52.5 & 55.1 & 66.2 \\
GPT-5.5 & 40.6 & 16.1 & 29.3 & \underline{29.8} & 22.0 & 14.0 & 49.2 & 58.1 & 18.3 & 42.1 & 65.3 & 70.4 & \underline{72.8} \\
\midrule
\rowcolor{gray!15} \multicolumn{14}{c}{\textit{\textbf{Zero-Shot (Open-Source Models)}}} \\
Qwen3-VL-8B-Instruct & 24.6 & 13.7 & 18.6 & 13.3 & 13.2 & 8.0 & 22.4 & 31.6 & 12.6 & 27.5 & 51.8 & 38.7 & 43.8 \\
Qwen3.5-9B & 28.0 & 13.9 & 22.4 & 17.7 & 17.2 & 10.7 & 38.6 & 48.3 & 13.9 & 25.3 & 35.5 & 42.0 & 50.8 \\
InternVL3.5-8B-Instruct & 30.0 & 12.7 & 23.2 & 22.4 & 16.9 & 10.5 & 48.4 & 54.4 & 15.7 & 31.9 & 46.0 & 31.4 & 46.0 \\
\midrule
\rowcolor{gray!15} \multicolumn{14}{c}{\textit{\textbf{Panoramic Fine-Tuned}}} \\
PanoLM-7B & \underline{45.5} & \underline{34.8} & \underline{33.5} & 28.2 & \underline{28.5} & \textbf{18.6} & \underline{50.2} & \underline{60.1} & \underline{23.7} & \underline{42.9} & \textbf{75.7} & \textbf{76.7} & \underline{72.8} \\
\textbf{\textit{Minding360$^\circ$} (Ours)} & \textbf{51.5} & \textbf{43.2} & \textbf{52.2} & \textbf{40.1} & \textbf{44.9} & \underline{17.8} & \textbf{54.5} & \textbf{61.0} & \textbf{30.0} & \textbf{46.9} & \underline{75.3} & \underline{74.9} & \textbf{76.7} \\
\bottomrule
\end{tabular}
}
\caption{Quantitative results of commercial, open-source, and fine-tuned models on PanoVQA. This benchmark evaluates both panoramic spatial understanding and safety awareness across Normal, Occluded, and Accident autonomous driving scenarios.}
\label{tab:performance_panovqa}
\end{table*}

\section{Experiments}

\subsection{Experimental Settings}

\subsubsection{Evaluation Benchmarks}
We evaluate model performance on PanoSpace-Bench~\cite{wang2026panoworld}, PanoVQA~\cite{fan2026more}, and H$^*$Bench~\cite{yu2026thinking}.
\noindent\textbf{(1) PanoSpace-Bench} encompasses a total of 2,000 evaluation samples.
This benchmark comprehensively assesses model performance across panoramic localization, spherical relational reasoning, omnidirectional 3D spatial reasoning, and ERP representation properties.
\noindent\textbf{(2) PanoVQA} comprises 12 open-ended Visual Question Answering (VQA) tasks tailored for autonomous driving, featuring a large-scale collection of 115k test samples.
It primarily evaluates spatial understanding and safety awareness within Normal, Occluded, and Accident driving scenarios.
\noindent\textbf{(3) H$^*$Bench} consists of 600 evaluation samples for the Humanoid Object Search (HOS) task and 400 for the Humanoid Path Search (HPS) task.
This benchmark requires the model to predict the rotation angles (\ie, yaw and pitch) of the target relative to the scene center, assessing the model's panoramic spatial perception capabilities.

\subsubsection{Evaluation Metrics}
On PanoSpace-Bench, we assess the model using average score for multiple-choice questions and mean Intersection over Union (mIoU) for Bounding Field of View (BFOV) localization.
On H$^*$Bench, we measure the performance using the average success rate.
Furthermore, for PanoVQA, we follow the official evaluation protocol, employing GPT-4o-mini~\cite{hurst2024gpt} to generate scores from 1 to 5 and normalize them to a 1-100 scale.
\subsubsection{Implementation Details}
We employ the advanced MLLM Qwen3.5-9B~\cite{qwen3.5} as the backbone.
For each benchmark, we conduct SFT using its corresponding training set, without relying on any additional data.
In both the training and inference phases, we prefix a sequence of 6 spatial and 6 semantic placeholder tokens to the generation sequence, facilitating the prediction of target latent representations.
Additionally, on PanoSpace-Bench and PanoVQA, while the pre-trained 3D encoder remains frozen, we conduct full-parameter fine-tuning on all remaining modules for one epoch with a global batch size of 64.
We utilize the AdamW~\cite{loshchilov2017decoupled} optimizer, setting the maximum learning rates to 1e-4 for the adaptive fusion module, along with the 3D and 2D latent reconstruction decoders, and 1e-6 for the remaining trainable modules.
In the overall loss formulation, we configure $\lambda_{\text{sem}}$ as 1.5 to emphasize the importance of reconstructing target semantics from the latent space.
For H$^*$Bench, we simply adjust the training configuration to 15 epochs with a global batch size of 16, while keeping all other settings identical to those of PanoSpace-Bench and PanoVQA.
All experiments are conducted on 8 NVIDIA H100 GPUs.
\subsection{Performance Comparison}
To comprehensively evaluate the performance of various models, we initially assess the zero-shot capabilities of commercial and open-source models across each benchmark.
Furthermore, to validate the effectiveness of our approach, we compare \textit{Minding360$^\circ$} with previous SOTA methods.
\subsubsection{Quantitative Results on PanoSpace-Bench}
As demonstrated in Table~\ref{tab:performance_panospace_bench}, \textit{Minding360$^\circ$} outperforms PanoWorld by 27.9 points in average score across all tasks.
Specifically, on the challenging 3D spatial reasoning task suite, our approach achieves an average score of 74.8, thoroughly validating the effectiveness of panoramic 3D spatial modeling.
Furthermore, \textit{Minding360$^\circ$} surpasses not only open-source models with comparable parameter scales, such as Qwen3-VL-8B-Instruct~\cite{bai2025qwen3} and Qwen3.5-9B~\cite{qwen3.5}, but also commercial models with powerful spatial understanding capabilities, including Qwen3.7-Max~\cite{qwen3.7}, Gemini-3.1-Pro~\cite{google_gemini_3} and GPT-5.5~\cite{singh2025openai}.
\begin{table}[tp]
\centering
\renewcommand{\arraystretch}{1.1}
\resizebox{\columnwidth}{!}{%
\huge
\begin{tabular}{l|ccc|cc}
\toprule
\textbf{Method} & \textbf{Overall} & \textbf{HOS} & \textbf{HPS} & \textbf{Yaw Acc.} & \textbf{Pitch Acc.} \\
\midrule
\rowcolor{gray!15} \multicolumn{6}{c}{\textit{\textbf{Zero-Shot (Commercial Models)}}} \\
Qwen3.7-Max & 25.8 & 20.0 & 34.5 & 39.1 & 43.2  \\
Gemini-3.5-Flash & 51.7 & 50.5 & 53.5 & 65.4 & 66.8  \\
GPT-5.5 & 62.9 & 66.3 & 57.8 & 67.7 & 82.3  \\
Gemini-3.1-Pro & 68.1 & 69.2 & \underline{66.5} & 73.8 & 83.0  \\
\midrule
\rowcolor{gray!15} \multicolumn{6}{c}{\textit{\textbf{Zero-Shot (Open-Source Models)}}} \\
Qwen3-VL-8B-Instruct & 13.1 & 15.0 & 10.3 & 16.8 & 39.2 \\
InternVL3.5-8B-Instruct & 14.9 & 18.0 & 10.2 & 19.2 & 38.5 \\
Qwen3.5-9B & 19.4 & 26.2 & 9.3 & 23.5 & 46.5 \\
\midrule
\rowcolor{gray!15} \multicolumn{6}{c}{\textit{\textbf{Perspective-View Fine-Tuned}}} \\
HVS-3B & 38.4 & 47.3 & 24.9 & - & - \\
\midrule
\rowcolor{gray!15} \multicolumn{6}{c}{\textit{\textbf{Panoramic Fine-Tuned}}} \\
PanoWorld & \underline{70.1} & \underline{73.1} & 64.2 & \underline{74.1} & \underline{85.5} \\
\textbf{\textit{Minding360$^\circ$} (Ours)} & \textbf{74.6} & \textbf{74.3} & \textbf{75.0} & \textbf{77.3} & \textbf{91.2} \\
\bottomrule
\end{tabular}
}
\caption{Quantitative results of commercial, open-source, and fine-tuned models on H$^*$Bench. This benchmark evaluates panoramic spatial perception across HOS and HPS tasks.}
\label{tab:performance_H_bench}
\end{table}
\subsubsection{Quantitative Results on PanoVQA}
Table~\ref{tab:performance_panovqa} presents the performance of various models on panoramic spatial understanding in autonomous driving tasks.
The results indicate that our approach exhibits superior performance compared to the previous SOTA method PanoLM~\cite{fan2026more} in terms of the overall score across the Normal, Occluded, and Accident scenarios.
In particular, the dual-encoder architecture encodes the panoramic 3D spatial and 2D semantic representations, effectively enhancing the MLLM's spatial perception capabilities.
By implicitly predicting the 3D and 2D representations of task-relevant regions, the dual-stream latent prediction paradigm precisely guides the model to focus on potential driving risks.
Notably, even advanced commercial models including Gemini-3.5-Flash~\cite{google_gemini_3} and open-source models such as InternVL3.5-8B-Instruct~\cite{wang2025internvl3} achieve overall scores of merely 33.3 and 30.0, respectively, thereby further demonstrating that our work significantly advances the development of panoramic spatial understanding.
\subsubsection{Quantitative Results on H$^*$Bench}
Table~\ref{tab:performance_H_bench} reports the success rates for the HOS and HPS tasks.
\textit{Minding360$^\circ$} achieves state-of-the-art performance across all evaluation metrics, validating the effectiveness of our approach in panoramic visual search.
Specifically, HVS~\cite{chen2026think} transforms the panoramic spatial perception task into a sequential exploration of multiple perspective views, demonstrating limited performance.
Furthermore, compared to the PanoWorld baseline, which is fine-tuned on panoramic images, our approach improves the average success rate across both the HOS and HPS tasks from 70.1\% to 74.6\%.
\subsection{Ablation Study and Analysis}
To comprehensively validate the proposed dual-encoder architecture and the dual-stream latent prediction paradigm, we conduct ablation studies on each individual component.
As shown in Table~\ref{tab:comprehensive_ablation}, each component consistently contributes to performance improvements.
Specifically, building upon the dual-encoder architecture, incorporating the dual-stream latent prediction significantly improves the overall accuracy from 78.2\% to 87.3\%, verifying the efficacy of our method.
Based on this, we analyze the impact of the number of latent tokens on model performance.
The first row of Table~\ref{tab:latent_num_ablation} indicates that an insufficient number of latent tokens limits the model's capacity to predict the 3D spatial and 2D semantic representations of the targets within the latent space, leading to degraded performance.
Moreover, the subsequent rows in Table~\ref{tab:latent_num_ablation} exhibit comparable performance, demonstrating that the token capacities in these configurations are adequate to guide the model to focus on task-relevant regions.
To achieve an optimal trade-off between model performance and inference efficiency, we configure both the spatial and semantic latent token counts to 6.
Moreover, to validate the influence of the semantic reconstruction loss weight $\lambda_{\text{sem}}$ on model performance, we conduct ablation studies across various settings of this hyperparameter.
As shown in Table~\ref{tab:semantic_reconstruction_loss_ablation}, when $\lambda_{\text{sem}}$ equals 0.5 and 1.0, the model struggles to learn the reconstruction of the target's 2D semantic features, leading to suboptimal performance.
With the increase of $\lambda_{\text{sem}}$, the model exhibits superior performance, further validating the effectiveness of our approach.
\begin{table}[tp]
\centering
\resizebox{\columnwidth}{!}{%
\huge
\begin{tabular}{ccc|c}
\toprule
\textbf{Dual-Encoder} & \textbf{Semantic Latent Pred.} & \textbf{Spatial Latent Pred.} & \textbf{Overall} \\
\midrule
-- & -- & -- & 77.2 \\
\checkmark & -- & -- & 78.2 \\
\checkmark & \checkmark & -- & 83.5 \\
\checkmark & -- & \checkmark & \underline{85.4} \\
-- & \checkmark & \checkmark & 85.3 \\
\midrule
\rowcolor{gray!15}
\checkmark & \checkmark & \checkmark & \textbf{87.3} \\
\bottomrule
\end{tabular}
}
\caption{Ablation study of components in the \textit{Minding360$^\circ$} framework on PanoSpace-Bench.}
\label{tab:comprehensive_ablation}
\end{table}
\begin{table}[tp]
\centering
\renewcommand{\arraystretch}{1.0}
\setlength{\tabcolsep}{12pt}
\resizebox{\columnwidth}{!}{%
\small
\begin{tabular}{cc|c}
\toprule
\textbf{Semantic Latent Tokens} & \textbf{Spatial Latent Tokens} & \textbf{Overall} \\
\midrule
3 & 3 & 85.2 \\
\rowcolor{gray!20} 6 & 6 & \textbf{87.3} \\
12 & 12 & \underline{87.1} \\
24 & 24 &  86.5 \\
\bottomrule
\end{tabular}
}
\caption{Ablation study of the number of semantic and spatial latent tokens on PanoSpace-Bench.}
\label{tab:latent_num_ablation}
\vspace{-0.1cm}
\end{table}
\begin{table}[tp]
\centering
\renewcommand{\arraystretch}{1.0}
\setlength{\tabcolsep}{9.5pt}
\resizebox{\columnwidth}{!}{%
\begin{tabular}{c|cccc}
\toprule
\textbf{Setting} & $\boldsymbol{\lambda_{\text{sem}}} = 0.5$ & $\boldsymbol{\lambda_{\text{sem}}} = 1.0$ & \cellcolor{gray!20}$\boldsymbol{\lambda_{\text{sem}}} = 1.5$ & $\boldsymbol{\lambda_{\text{sem}}} = 2.0$ \\
\midrule
\textbf{Overall} & 85.3 & 85.6 & \cellcolor{gray!20}\textbf{87.3} & \underline{86.7} \\
\bottomrule
\end{tabular}
}
\caption{Ablation study of the semantic reconstruction loss weight on PanoSpace-Bench.}
\label{tab:semantic_reconstruction_loss_ablation}
\vspace{-0.1cm}
\end{table}
\section{Visualization}
\begin{figure}[tp]
    \centering
    \includegraphics[width=\linewidth]{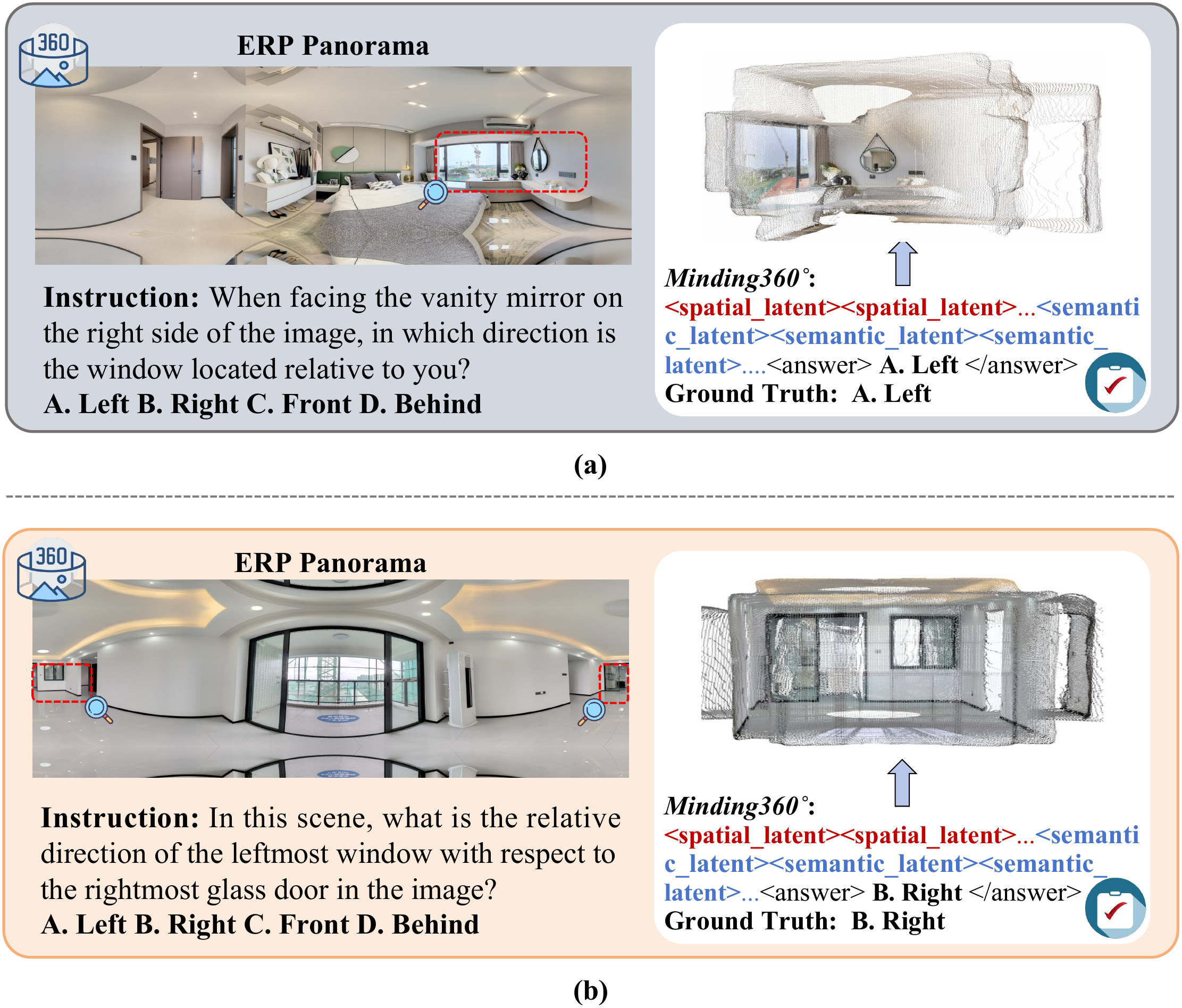}
    \captionof{figure}{Visualization of the predicted spatial latent representation for the target region.}
\label{fig:visualization}
\vspace{-0.2cm}
\end{figure}

To qualitatively evaluate the efficacy of our proposed target-oriented latent prediction, Figure~\ref{fig:visualization} shows the reconstructed 3D scenes derived from the predicted spatial latent representation.
Specifically, as shown in Figure~\ref{fig:visualization} (a), the model first leverages spatial latent tokens to accurately model the 3D space of the target region, and subsequently attends to the ``vanity mirror'' and ``window'' under the guidance of the semantic latent token.
Building upon this, our approach correctly analyzes the relative positional relationship between the two objects.
Furthermore, Figure~\ref{fig:visualization} (b) shows that \textit{Minding360$^\circ$} internalizes the spatial and semantic representations of targets at the boundaries, overcoming the boundary continuity challenge in panoramic spatial understanding.

\section{Conclusion}
In this work, we propose the \textit{Minding360$^\circ$} framework, integrating panoramic 3D spatial modeling with target-oriented latent prediction to enhance the model's holistic spatial understanding of omni-scenes.
In particular, to overcome the spatial distortions inherent in ERP panoramas, we design a dual-encoder architecture consisting of a 2D encoder to capture panoramic semantic representations, and a 3D encoder to model spatial representations.
This architecture effectively facilitates the spatial perception of omni-scenes for MLLMs.
Furthermore, to mitigate the distraction of massive context-irrelevant elements, we propose a dual-stream latent predictive paradigm, leveraging spatial and semantic latent tokens to predict the 3D and 2D representations of the target.
This paradigm guides the model to precisely focus on task-relevant regions, facilitating the generation of more accurate responses. 
Comprehensive experiments demonstrate that the proposed \textit{Minding360$^\circ$} framework consistently achieves state-of-the-art performance across multiple benchmarks.
In the future, we intend to explore reinforcement learning for visual attention~\cite{wang2026visually,chu2026gpg} to enhance target-focused perception in panoramic scenes.

\bibliography{aaai2027}


\clearpage
\setcounter{page}{1}
\appendix
\maketitlesupplementary

\section{Analysis of Dual-Encoder Architecture}
To validate the advantages of the adaptive fusion module within the dual-encoder architecture, we compare it with directly concatenating the 3D visual tokens from PanoVGGT after the 2D visual tokens from the MLLM's visual encoder.
As demonstrated in Table~\ref{tab:ablation_study_of_feature_fusion}, the adaptive fusion module exhibits superior performance over the concatenation baseline.
The improvement validates that this progressive fusion strategy effectively enhances the model's 3D spatial perception capabilities while preserving its original knowledge.
Furthermore, this adaptive fusion mechanism constrains the increase of visual tokens input to the LLM, thereby avoiding additional computational overhead.
\begin{table}[h]
\centering
\renewcommand\arraystretch{0.85}
\setlength{\tabcolsep}{12pt}
\scriptsize
\resizebox{0.8\columnwidth}{!}{%
\begin{tabular}{l|c}
\hline
\rule{0pt}{1.1em}\textbf{Setting} & \textbf{Overall Accuracy} \\
\midrule
Concatenate & 85.1 \\
\rowcolor{gray!20} \textbf{Adaptive Fusion (Ours)} & \textbf{87.3} \\
\hline
\end{tabular}
}
\caption{Ablation study of mechanisms for fusing 2D and 3D visual features on PanoSpace-Bench.}
\label{tab:ablation_study_of_feature_fusion}
\vspace{-0.2cm}
\end{table}
\section{Analysis of Dual-Stream Latent Prediction}
\begin{figure}[ht]
    \centering
    \includegraphics[width=\linewidth]{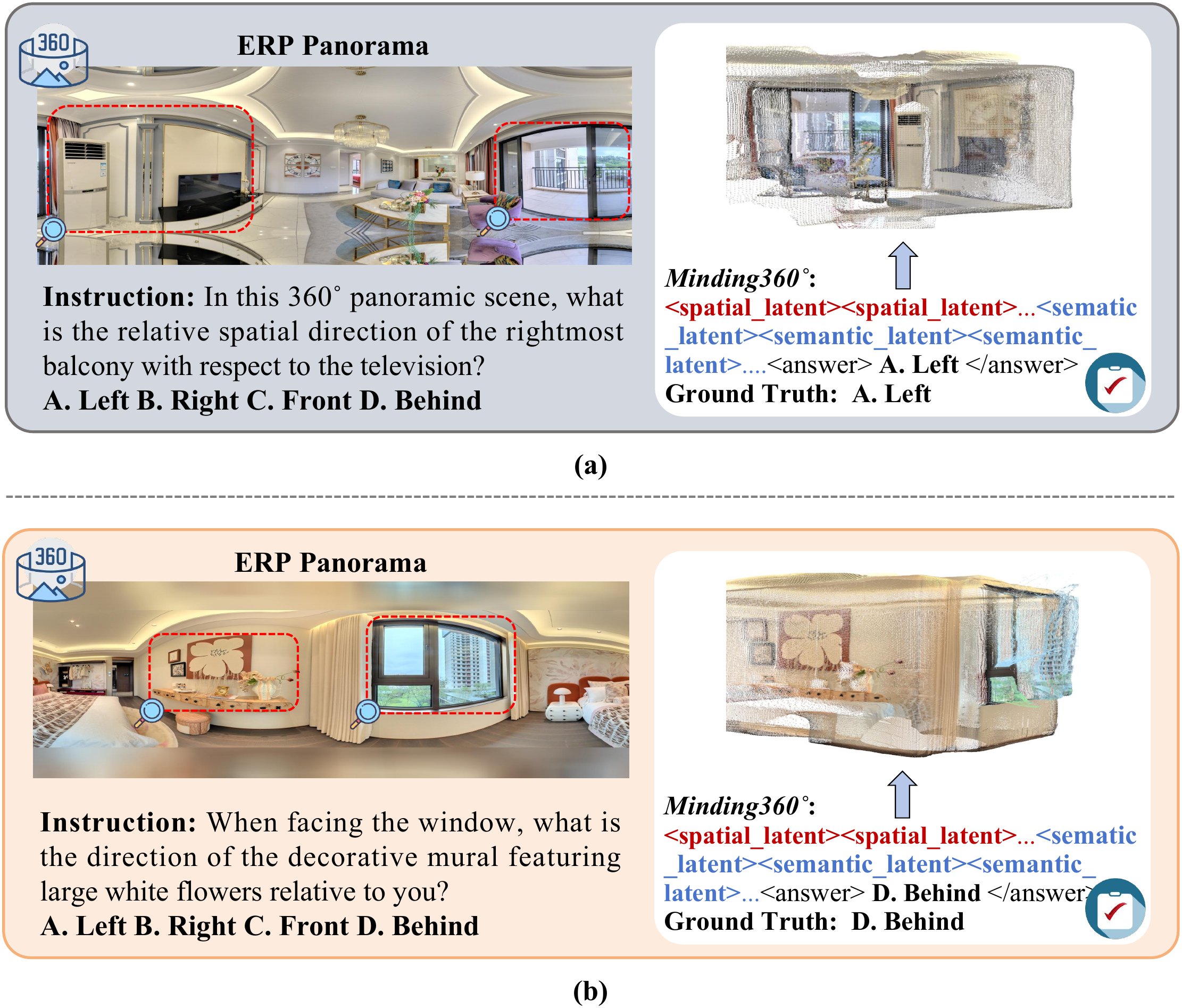}
    \caption{Qualitative analysis of the predicted spatial latent representation for the target region.}
\label{fig:appendix_visualization_dual_stream}
\end{figure}

%
%
\noindent\textbf{Ablation study of the latent prediction paradigm.} To comprehensively validate the superiority of the proposed dual-stream latent prediction over the single-stream spatial or semantic baselines, we conduct ablation studies by keeping the total number of latent tokens consistent across all settings.
As shown in Table~\ref{tab:ablation_study_of_latent_prediction_paradigm}, the dual-stream latent prediction achieves superior performance, validating the effectiveness of our design.
This integration of spatial and semantic latent representations for the target region comprehensively enhances the model's omni-scene understanding capabilities.
\begin{table}[h]
\centering
\renewcommand{\arraystretch}{1.0}
\setlength{\tabcolsep}{12pt}
\resizebox{\columnwidth}{!}{
\small
\begin{tabular}{cc|c}
\toprule
\textbf{Semantic Latent Tokens} & \textbf{Spatial Latent Tokens} & \textbf{Overall} \\
\midrule
12 & 0 & 84.6 \\
0 & 12 & 85.7 \\
\rowcolor{gray!20} 6 & 6 & \textbf{87.3} \\
\bottomrule
\end{tabular}
}
\caption{Ablation study of the latent prediction paradigm on PanoSpace-Bench.}
\label{tab:ablation_study_of_latent_prediction_paradigm}
\end{table}
\noindent\textbf{Ablation study of the relative ordering between spatial and semantic latent tokens.} To investigate the impact of the relative ordering between spatial and semantic latent tokens on model performance, we perform ablation experiments as presented in Table~\ref{tab:ablation_study_of_latent_token_order}.
The results demonstrate that our approach is robust to the relative ordering of the latent tokens.
\begin{table}[h]
\centering
\renewcommand\arraystretch{0.9}
\setlength{\tabcolsep}{14pt}
\tiny
\resizebox{0.8\columnwidth}{!}{%
\begin{tabular}{l|c}
\hline
\rule{0pt}{1.1em}\textbf{Setting} & \textbf{Overall Accuracy} \\
\midrule
Semantic $\rightarrow$ Spatial & 87.1 \\
\rowcolor{gray!20} Spatial $\rightarrow$ Semantic & \textbf{87.3} \\
\hline
\end{tabular}
}
\caption{Ablation study of the relative ordering between spatial and semantic latent tokens on PanoSpace-Bench.}
\label{tab:ablation_study_of_latent_token_order}
\vspace{-0.25cm}
\end{table}
\noindent\textbf{Qualitative Analysis.} To qualitatively evaluate the effectiveness of the target-oriented latent prediction, Figure~\ref{fig:appendix_visualization_dual_stream} presents the reconstructed 3D scenes.
These visualizations are derived from the predicted spatial latent representation of the target region.
As demonstrated in Figure~\ref{fig:appendix_visualization_dual_stream} (a), the model initially utilizes spatial latent tokens to model the 3D space of the target region at the panoramic boundary, and is subsequently guided by semantic latent tokens to attend to the ``balcony'' and ``television''.
Based on this, our approach accurately infers the relative spatial relationship between the two objects.
As shown in Figure~\ref{fig:appendix_visualization_dual_stream} (b), \textit{Minding360$^\circ$} not only precisely predicts the 3D latent representation of the task-relevant region but also accurately reasons about the spatial relationships from an egocentric perspective.
This validates that our approach overcomes the challenges of inherent spatial distortion and the distraction of context-irrelevant elements in panoramas, effectively enhancing the model's holistic spatial understanding of omni-scenes.
\begin{figure}[tp]
    \centering
    \includegraphics[width=\linewidth]{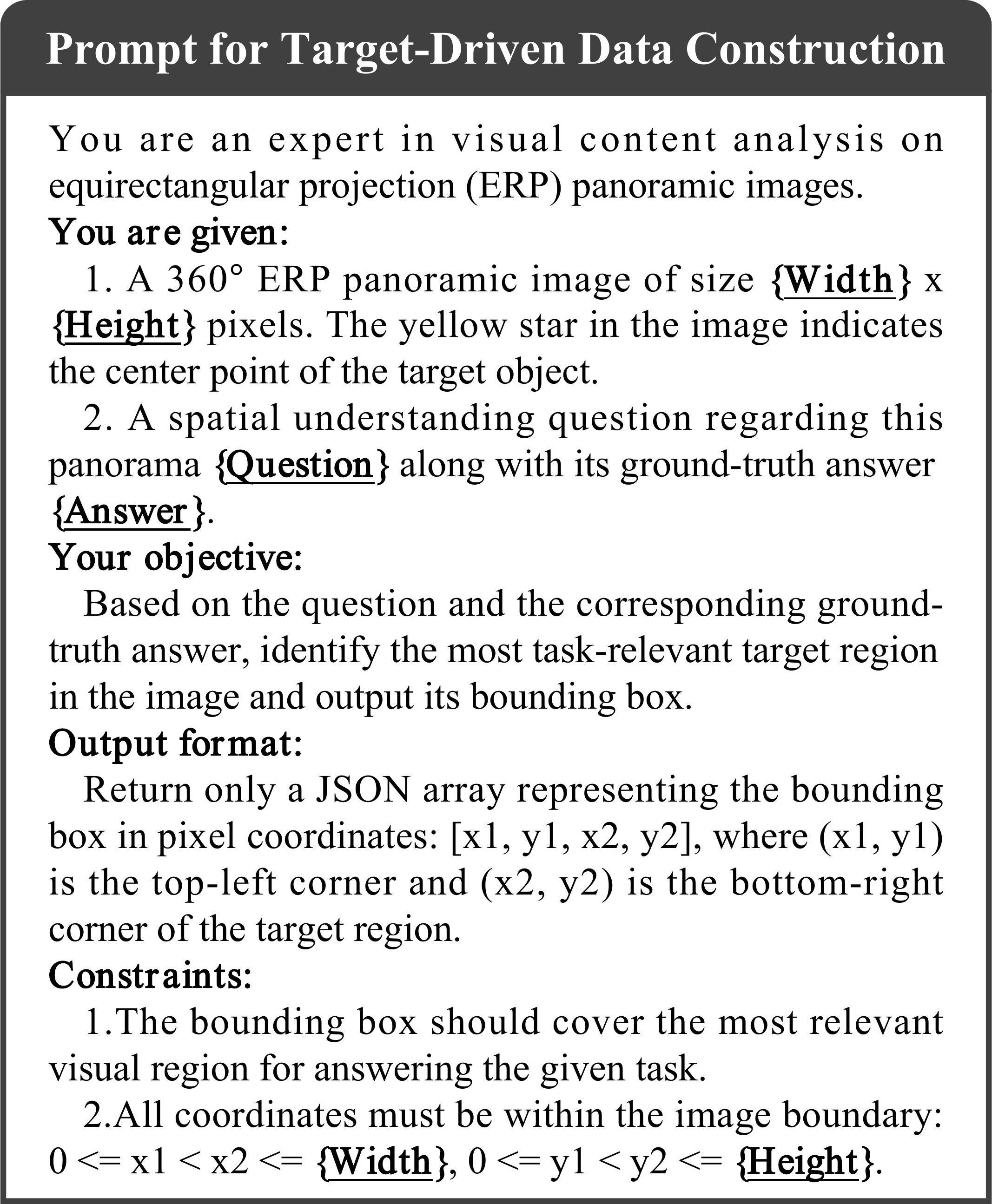}
    \caption{
     Prompt for the target-driven data construction.
    }
\label{fig:prompt_for_target_driven_data_construction}
\end{figure}
\section{Analysis of Target-Driven Data Construction}
\begin{figure}[tp]
    \centering
    \includegraphics[width=\linewidth]{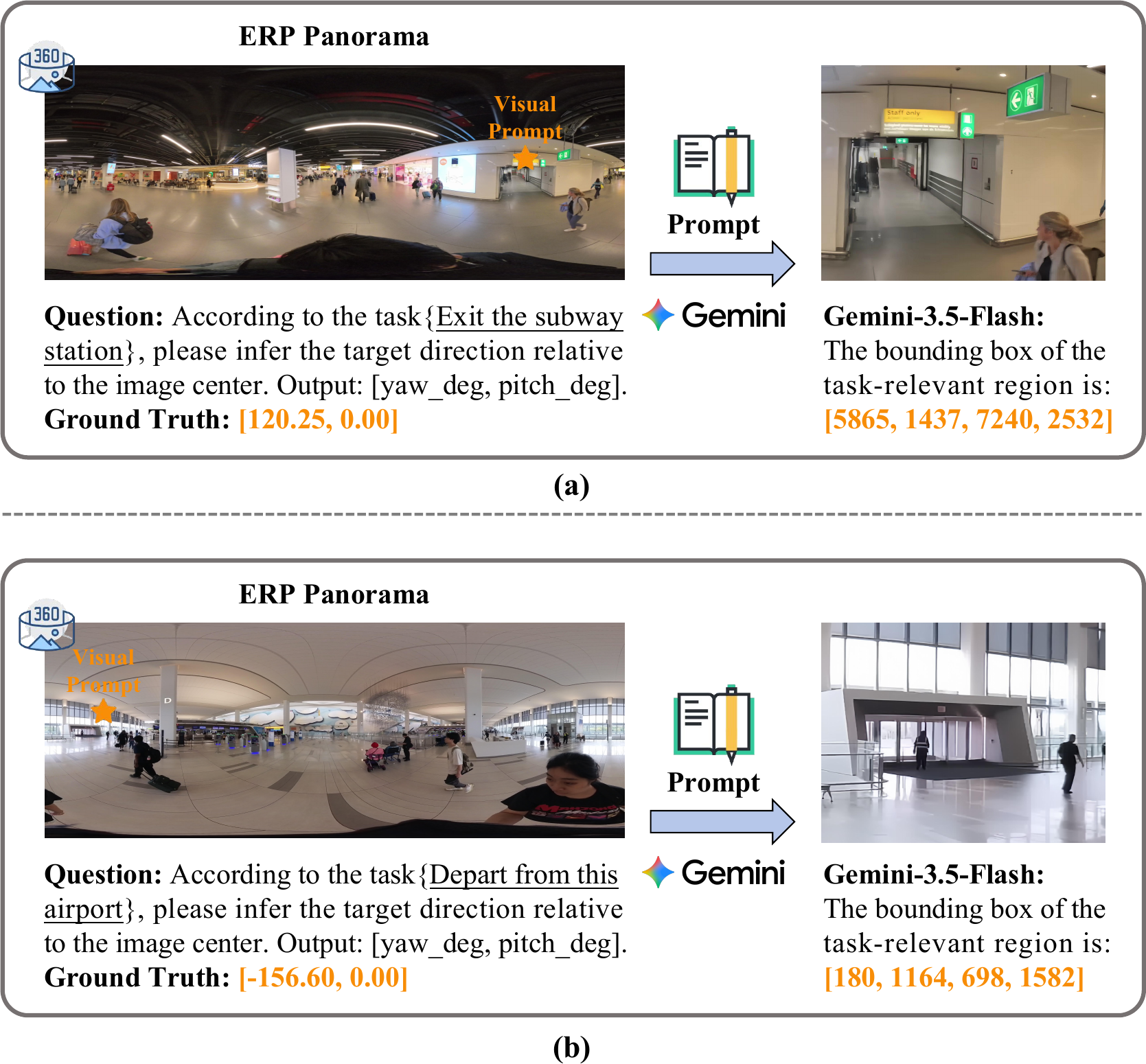}
    \caption{Qualitative examples of Gemini-3.5-Flash output during target-driven data construction.}
\label{fig:appendix_data_examples}
\end{figure}

To extract the 2D semantic and 3D spatial features of task-relevant regions, we introduce the target-driven data construction strategy.
In particular, Figure~\ref{fig:prompt_for_target_driven_data_construction} illustrates the prompt for Gemini-3.5-Flash to reason about the target regions.
As demonstrated in Figure~\ref{fig:appendix_data_examples}, the advanced MLLM accurately predicts the corresponding bounding box coordinates conditioned on the text and visual prompts.
Moreover, to ensure data quality, we randomly sample a 10\% subset from each dataset for human verification and rectify inaccurate labels.
The overall mIoU between Gemini-3.5-Flash and human annotations achieves 83.2\%, validating the effectiveness of our strategy.
Subsequently, we convert the bounding box coordinates into patch indices within the panorama to extract the 3D and 2D features of the target, interpolating both feature sequences to a fixed length of $P=256$.
Specifically, regarding the scene captioning task within the PanoSpace-Bench and PanoVQA training sets, we directly employ the panoramas to serve as the task-relevant regions.
\section{Analysis of Inference Efficiency}
In this section, we further analyze the effect of the proposed dual-encoder architecture and dual-stream latent prediction on inference efficiency.
Specifically, we conduct ablation studies on PanoSpace-Bench utilizing one NVIDIA H20 GPU.
Table~\ref{tab:ablation_on_inference_efficiency} demonstrates that the dual-encoder architecture introduces a moderate latency, decreasing the inference speed from 1.39~samples/s to 1.21~samples/s.
Furthermore, the latency associated with the dual-stream latent prediction remains negligible, merely dropping the throughput from 1.21~samples/s to 1.19~samples/s.
In future work, we intend to explore more efficient approaches to enhance the holistic spatial understanding of MLLMs within omni-scenes.
\begin{table}[ht]
\centering
\resizebox{\columnwidth}{!}{%
\huge
\begin{tabular}{ccc|c}
\toprule
\textbf{Dual-Encoder} & \textbf{Semantic Latent Pred.} & \textbf{Spatial Latent Pred.} & \textbf{Samples/s} \\
\midrule
-- & -- & -- & 1.39 \\
\checkmark & -- & -- & 1.21 \\
\checkmark & \checkmark & -- & 1.20 \\
\midrule
\rowcolor{gray!20} \checkmark & \checkmark & \checkmark & 1.19 \\
\bottomrule
\end{tabular}
}
\caption{Effect of components in the \textit{Minding360$^\circ$} framework on inference efficiency across PanoSpace-Bench.}
\label{tab:ablation_on_inference_efficiency}
\end{table}

\end{document}